\documentclass[10pt,twocolumn]{article}
\usepackage[T1]{fontenc}
\usepackage[utf8]{inputenc}
\usepackage{newtxtext,newtxmath}
\usepackage[letterpaper,top=0.85in,bottom=0.9in,left=0.78in,right=0.78in,columnsep=0.27in]{geometry}
\usepackage{microtype,booktabs,xcolor,graphicx,enumitem,amsmath,url,array,tabularx}
\usepackage[font=small,labelfont=bf,skip=4pt]{caption}
\usepackage[numbers,sort&compress]{natbib}
\usepackage{tikz,pgfplots}
\usetikzlibrary{positioning,arrows.meta,fit,calc,backgrounds}
\pgfplotsset{compat=1.17}
\usepackage[colorlinks=true,allcolors=umgreen]{hyperref}

\definecolor{umgreen}{HTML}{005030}
\definecolor{umorange}{HTML}{D9601A}
\definecolor{midgray}{HTML}{8A8F8C}
\definecolor{ink}{HTML}{1F2A26}
\definecolor{tint}{HTML}{EEF3F0}
\definecolor{otint}{HTML}{FCEBDD}

\setlist{nosep,leftmargin=1.2em}
\newcommand{\ph}[1]{\texttt{\small[#1]}}
\newcommand{\aegis}{AEGIS}
\newcommand{\HoDirect}{1{,}117}
\newcommand{\HoIds}{1{,}555}
\newcommand{\HoItems}{180}
\newcommand{\HoKeep}{338}

\newcommand{\HoNoLegalFilterKeepK}{31}

\newcommand{\HoPresidioCleanK}{18}

\newcommand{\HoPresidioDirectPct}{59.0}
\newcommand{\HoPresidioExtra}{869}
\newcommand{\HoPresidioExtraPct}{43}

\newcommand{\HoPresidioKeepPct}{56.2}

\newcommand{\HoPresidioSpans}{2{,}006}

\newcommand{\HoStrictCleanK}{103}

\newcommand{\HoStrictDirectCI}{87.0--90.7}
\newcommand{\HoStrictDirectK}{994}
\newcommand{\HoStrictDirectN}{1{,}117}
\newcommand{\HoStrictDirectPct}{89.0}
\newcommand{\HoStrictExtra}{256}
\newcommand{\HoStrictExtraPct}{13}

\newcommand{\HoStrictKeepK}{279}
\newcommand{\HoStrictKeepPct}{82.5}

\newcommand{\HoStrictMissAddrStreet}{8}
\newcommand{\HoStrictMissAddrZip}{18}
\newcommand{\HoStrictMissAddresses}{26}
\newcommand{\HoStrictMissAll}{123}
\newcommand{\HoStrictMissNumbers}{76}
\newcommand{\HoStrictMissOrgs}{13}
\newcommand{\HoStrictMissOrgsCaps}{12}
\newcommand{\HoStrictMissPeople}{8}

\newcommand{\HoStrictOrgPct}{95}

\newcommand{\HoStrictPersonPct}{98}

\newcommand{\HoStrictSpans}{2{,}044}

\newcommand{\LongIds}{3{,}844}

\newcommand{\LongNoWindowsFirstPct}{86}

\newcommand{\LongNoWindowsMidPct}{39}

\newcommand{\LongNoWindowsNamesPct}{44.2}

\newcommand{\LongStrictNamesN}{1{,}951}

\newcommand{\StrMidLowerPct}{33}

\newcommand{\StrNoSecondPassCapsPct}{69}

\newcommand{\StrNoSecondPassLowerPct}{33}

\newcommand{\StrPresidioLowerPct}{91.5}

\newcommand{\StrStrictAmbigPct}{69.5}

\newcommand{\StrStrictFiveMin}{96.5}

\newcommand{\StrStrictLowerPct}{96.5}

\newcommand{\StrStrictOrgCapsPct}{47.5}

\newcommand{\TimeHoMedian}{0.79}
\newcommand{\TimeHoPNinety}{1.44}
\newcommand{\TimeHoWords}{132}
\newcommand{\TimeLongMedian}{2.79}

\newcommand{\TimeTplMedian}{0.30}
\newcommand{\TimeTplPNinety}{0.42}
\newcommand{\TimeTplWords}{45}

\newcommand{\TplNerOnlyDirectPct}{49.9}

\newcommand{\TplNerOnlyRefsK}{17}

\newcommand{\TplNoLegalFilterRefsK}{17}

\newcommand{\TplOldDirectPct}{96.3}

\newcommand{\TplOldDobPct}{41}

\newcommand{\TplOldGovPct}{91}

\newcommand{\TplPatternsOnlyDirectPct}{50.1}

\newcommand{\TplPresidioAddrPct}{37}
\newcommand{\TplPresidioCleanK}{20}

\newcommand{\TplPresidioDirectPct}{68.7}

\newcommand{\TplPresidioPersonPct}{96}

\newcommand{\TplPresidioRefsPct}{65.0}

\newcommand{\TplStrictDirectCI}{99.78--99.99}
\newcommand{\TplStrictDirectK}{2{,}585}
\newcommand{\TplStrictDirectN}{2{,}586}
\newcommand{\TplStrictDirectPct}{99.96}

\newcommand{\TplStrictRestored}{366}

\makeatletter\let\tableinput\@@input\makeatother

\title{\vspace{-1.2em}\textbf{AEGIS: On-Device, Reversible Redaction of Client Information\\in Lawyers' Prompts to Cloud Language Models}}
\author{Or Cohen-Sasson\\[1pt]
{\normalsize Miami Law \& AI Lab, University of Miami School of Law}\\
{\normalsize\texttt{orcs@law.miami.edu}}}
\date{December 2026}

\begin{document}
\maketitle

\begin{abstract}
\noindent
A lawyer who sends a client matter to a cloud language model discloses the client's identity to a third party. We describe \aegis{}, an application that removes identifying details from a prompt on the lawyer's own computer, sends placeholders in their place, and restores the details in the answer. It combines a BERT named-entity model with 49 pattern detectors, a filter that keeps public legal references readable, a per-conversation placeholder table with coreference, and three levels that grade how much of a place or an amount the model may see. On 400 templated prompts with \TplStrictDirectN{} planted direct identifiers, \aegis{} removed \TplStrictDirectPct\% and kept all 494 legal references readable; Presidio in its default configuration removed \TplPresidioDirectPct\% and kept \TplPresidioRefsPct\%. On a held-out set of 180 prompts that a language model wrote from written instructions alone, \aegis{} removed \HoStrictDirectPct\% of \HoStrictDirectN{} direct identifiers (Presidio: \HoPresidioDirectPct\%). Its misses were mainly identifying numbers in layouts it had not anticipated, the ZIP codes of addresses that carry a unit number, and names in capitals or in lower case. In a three-arm experiment on thirty legal tasks, redaction at the Standard level cost no measurable answer quality ($-0.003$ on a scale from 0 to 1; 95\% interval $-0.022$ to $+0.014$), and the Strict level, which hides amounts, cost $0.032$. We also report the eight leaking defects that an adversarial review found in an earlier version that had passed its own tests. All test data are synthetic.
\end{abstract}

\section{Introduction}

Lawyers want to use large language models on client matters, and they owe those clients a duty of confidentiality. The models that do the best legal work run in a provider's cloud, so a prompt that describes a matter carries the client's name, employer, address and account numbers to a third party. Professional guidance in the United States treats this as a disclosure that can require the client's informed consent~\cite{aba2024formal512}, and a number of state ethics authorities name anonymizing the input as a safeguard~\cite{cohensasson2026prevention}. Contract terms with the provider are one safeguard. This paper is about another: removing the identifying details on the lawyer's own computer, before the prompt is sent, and putting them back in the answer.

De-identification of text is an old problem with mature tools, but the legal setting adds three requirements that general tools do not meet together. First, \emph{public law must stay readable}. A named-entity recognizer tags ``Miranda v.\ Arizona'', ``the Fourth Amendment'' and ``Delaware law'' as named entities. A tool that hides them hides the question. Second, \emph{the redaction must be reversible} and consistent across a conversation: the lawyer needs an answer about the real parties, and the model must follow who did what to whom. Third, \emph{how much to hide depends on the jurisdiction and on the client}, so the tool must let the lawyer choose and must say what each choice sends.

\aegis{} is a Windows application built for this setting. It combines a BERT named-entity model with pattern detectors for thirty kinds of structured identifier, a filter that keeps public legal references visible, a placeholder table that lives in memory for one conversation, and three redaction levels. This paper describes the design and reports how well it works. Our contributions are:

\begin{itemize}
\item A description of the system (Section~\ref{sec:system}): the detection pipeline, the rules that separate a client's name from a public legal reference, placeholder bookkeeping with coreference, and graded disclosure of places and amounts.
\item A measurement of redaction on four synthetic test sets (Sections~\ref{sec:setup} and~\ref{sec:results}), including a held-out set of 180 prompts that a language model wrote from instructions alone, with Presidio~\cite{presidio} in its default configuration as the baseline and the tool's own parts switched off one at a time.
\item A three-arm experiment on what redaction costs in answer quality (Section~\ref{sec:quality}).
\item An account of what testing found (Section~\ref{sec:history}): an earlier version passed its own tests while leaking in eight distinct ways.
\end{itemize}

\section{Related Work}
\label{sec:related}

\textbf{De-identification of text.} Removing identifiers from free text has been studied longest for clinical notes, where shared tasks established hybrid systems of statistical taggers and hand-written rules~\cite{stubbs2015automated}, followed by neural taggers~\cite{dernoncourt2017deidentification}. Court decisions are the legal counterpart~\cite{oksanen2019anoppi}, and the Text Anonymization Benchmark (TAB) annotates judgments of the European Court of Human Rights~\cite{pilan2022tab}. Two findings shape our design. Entity recognition is not anonymization: descriptions can identify a person whose name is gone~\cite{lison2021anonymisation,csanyi2021challenges}. And general tools do poorly on legal text: on TAB, Presidio in its default configuration masked 46\% of direct identifiers, largely because it missed case numbers~\cite{pilan2022tab}. Name detection also varies with the demographic group of a name~\cite{mansfield2022behind}, which is why our benchmark draws names from six pools.

\textbf{Sanitizing prompts to language models.} Models can reproduce their training text~\cite{carlini2021extracting}, and personal information turns up in prompts even for tasks such as translation and code editing~\cite{mireshghallah2024trustnobot}. A growing family of systems sanitizes the prompt on the user's side, and some restore the answer~\cite{edemacu2025privacy}: HaS~\cite{chen2023has}, Casper, a browser extension with rules, an entity model and a local language model~\cite{chong2025casper}, the user-led Rescriber~\cite{zhou2025rescriber}, PAPILLON's local and cloud model ensembles~\cite{siyan2025papillon}, and recent tools and benchmarks for reversible pseudonymization~\cite{beskorovainyi2026reversible,moon2026symmetra}. Closest to ours is LegalGuardian~\cite{demir2025legalguardian}, which masks and restores personal information in lawyers' prompts with an entity model or a local language model and reports detection F1 of 93\% and 97\% on synthetic immigration-law prompts. \aegis{} differs from these systems in three respects. It treats the visibility of public law as a requirement, with a filter built for it and a measurement of it. It grades disclosure by level instead of masking everything, a need others have also identified~\cite{ponomarenko2026capid}. And we report the failures of an earlier version, and results on development and held-out text side by side.

\section{System}
\label{sec:system}

\subsection{Setting and threat model}

The user is a lawyer who types or pastes text about a client matter and wants an answer from a cloud model. The party to protect against is everything beyond the lawyer's computer: the model provider, its logs, any later use of them, and anyone who obtains them. The goal is that the text leaving the computer does not let that party identify the client or the people in the matter by a direct identifier: a name, a contact detail, an address, or an identifying number.

Three things are outside the goal. \aegis{} does not defend the lawyer's own computer. It does not prevent identification from context: a prompt about ``the only cardiologist in'' a named small town identifies him with every name removed, and language models are good at exactly this inference~\cite{staab2024beyond}. And it does not check the model's answer.

\subsection{Architecture}

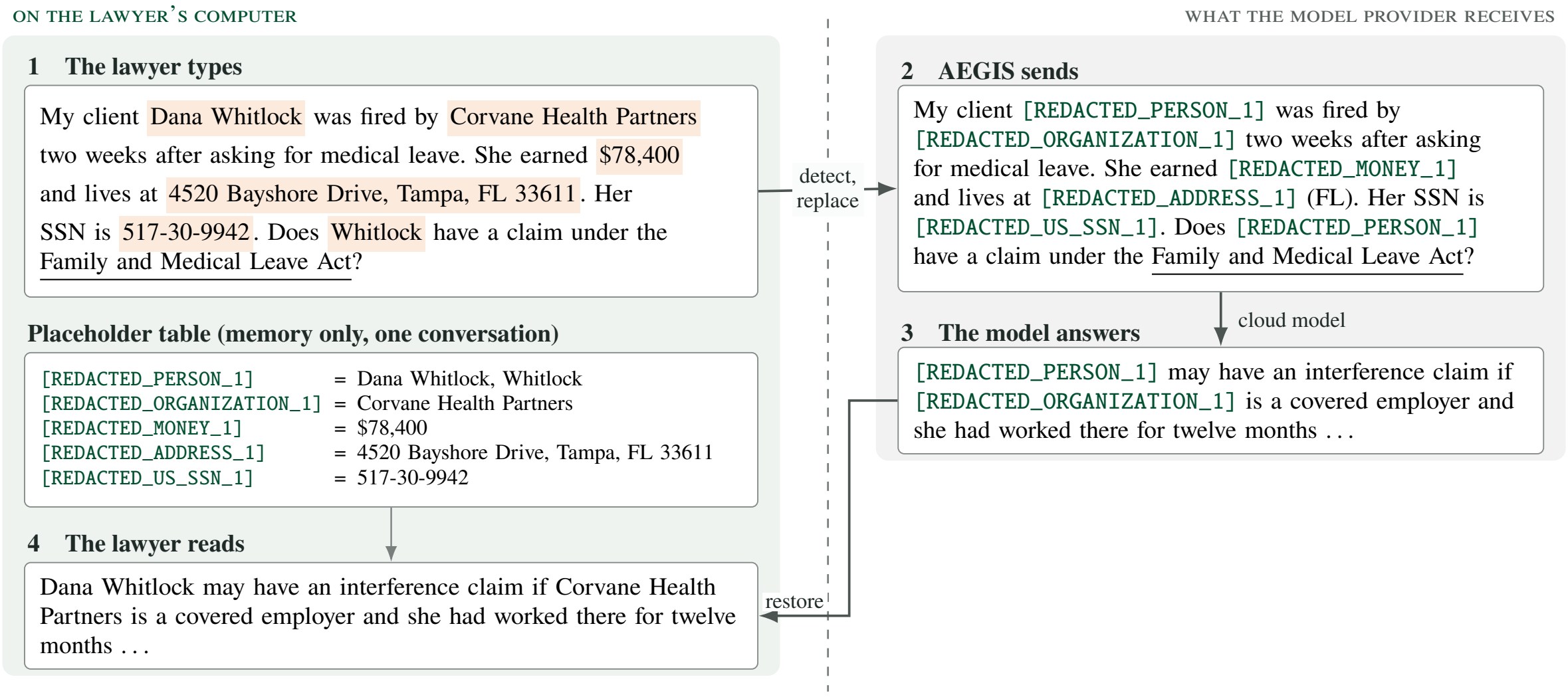
\begin{figure*}[t]
\centering
\resizebox{0.9\textwidth}{!}{% Figure 1: one message through AEGIS at the Strict level.
\newcommand{\idt}[1]{\begingroup\setlength{\fboxsep}{1pt}\colorbox{otint}{\strut #1}\endgroup}
\newcommand{\plh}[1]{\textcolor{umgreen}{\texttt{[#1]}}}
\newcommand{\kept}[1]{\underline{#1}}
\begin{tikzpicture}[
  font=\footnotesize,
  box/.style={draw=ink!55, line width=0.4pt, rounded corners=2pt, fill=white, align=left, text width=8.0cm, inner sep=5pt},
  lab/.style={font=\footnotesize\bfseries, text=ink, anchor=south west, inner sep=1pt},
  flow/.style={-{Latex[length=2.2mm]}, line width=0.8pt, draw=ink!80},
]

% 1 typed
\node[box, anchor=north west] (typed) at (0.05,0.05) {%
My client \idt{Dana Whitlock} was fired by \idt{Corvane Health Partners} two weeks after asking for medical leave. She earned \idt{\$78,400} and lives at \idt{4520 Bayshore Drive, Tampa, FL 33611}. Her SSN is \idt{517-30-9942}. Does \idt{Whitlock} have a claim under the \kept{Family and Medical Leave Act}?};
\node[lab] at ($(typed.north west)+(0,0.02)$) {1\quad The lawyer types};

% 2 sent
\node[box, anchor=north west, text width=7.0cm] (sent) at (10.0,0.05) {%
My client \plh{REDACTED\_PERSON\_1} was fired by \plh{REDACTED\_ORGANIZATION\_1} two weeks after asking for medical leave. She earned \plh{REDACTED\_MONEY\_1} and lives at \plh{REDACTED\_ADDRESS\_1} (FL). Her SSN is \plh{REDACTED\_US\_SSN\_1}. Does \plh{REDACTED\_PERSON\_1} have a claim under the \kept{Family and Medical Leave Act}?};
\node[lab] at ($(sent.north west)+(0,0.02)$) {2\quad \aegis{} sends};

% vault
\node[box, anchor=north west, fill=white, font=\scriptsize] (vault) at ($(typed.south west)+(0,-0.62)$) {%
\begin{tabular}{@{}l@{\ \,=\ \,}l@{}}
\plh{REDACTED\_PERSON\_1} & Dana Whitlock, Whitlock\\
\plh{REDACTED\_ORGANIZATION\_1} & Corvane Health Partners\\
\plh{REDACTED\_MONEY\_1} & \$78,400\\
\plh{REDACTED\_ADDRESS\_1} & 4520 Bayshore Drive, Tampa, FL 33611\\
\plh{REDACTED\_US\_SSN\_1} & 517-30-9942
\end{tabular}};
\node[lab] at ($(vault.north west)+(0,0.02)$) {Placeholder table (memory only, one conversation)};

% 3 answer
\node[box, anchor=north west, text width=7.0cm] (raw) at ($(sent.south west)+(0,-0.62)$) {%
\plh{REDACTED\_PERSON\_1} may have an interference claim if \plh{REDACTED\_ORGANIZATION\_1} is a covered employer and she had worked there for twelve months \ldots};
\node[lab] at ($(raw.north west)+(0,0.02)$) {3\quad The model answers};

% 4 restored
\node[box, anchor=north west] (shown) at ($(vault.south west)+(0,-0.62)$) {%
Dana Whitlock may have an interference claim if Corvane Health Partners is a covered employer and she had worked there for twelve months \ldots};
\node[lab] at ($(shown.north west)+(0,0.02)$) {4\quad The lawyer reads};

% the boundary of the computer, drawn under the arrows
\draw[dashed, line width=0.6pt, draw=ink!60] ($(typed.north east)!0.5!(sent.north west)+(0,0.75)$) -- ($(shown.south east)!0.5!(shown.south east -| sent.west)+(0,-0.25)$);
% arrows
\draw[flow] (typed.east) -- node[pos=0.5, fill=tint!30!white, font=\scriptsize, align=center, text=ink, inner sep=1.5pt] {detect,\\replace} (sent.west);
\draw[flow] (sent.south) -- node[right, font=\scriptsize, text=ink, xshift=2pt] {cloud model} (raw.north);
\draw[flow] (raw.west) -- ++(-0.55,0) |- node[pos=0.8, above, font=\scriptsize, text=ink, fill=white, inner sep=1pt, yshift=1pt] {restore} (shown.east);
\draw[-{Latex[length=1.8mm]}, line width=0.5pt, draw=ink!60] (vault.south) -- (shown.north);
\begin{scope}[on background layer]
\node[fit=(typed)(vault)(shown), fill=tint, rounded corners=4pt, inner xsep=7pt, inner ysep=9pt, yshift=7pt] (zoneA) {};
\node[fit=(sent)(raw), fill=black!5, rounded corners=4pt, inner xsep=7pt, inner ysep=9pt, yshift=7pt, minimum height=0pt] (zoneB) {};
\end{scope}
\node[anchor=south west, font=\footnotesize\scshape, text=umgreen] at ($(zoneA.north west)+(0,0.02)$) {on the lawyer's computer};
\node[anchor=south east, font=\footnotesize\scshape, text=ink!75] at ($(zoneB.north east)+(0,0.02)$) {what the model provider receives};
\end{tikzpicture}}
\caption{How \aegis{} handles one message at the Strict level. Boxes 1 and 2 and the table show the tool's actual output for a synthetic prompt; the answer in boxes 3 and 4 is illustrative. Orange: replaced. Underlined: a legal reference the filter keeps.}
\label{fig:pipeline}
\end{figure*}

\aegis{} is a local HTTP server and a user interface (Figure~\ref{fig:pipeline}). The server listens on the loopback interface only. The interface is a desktop window or a browser extension. The lawyer supplies an API key for a provider (Anthropic or OpenAI), which is sent only to that provider.

For each message the server (1) detects identifying spans, (2) replaces each with a typed, numbered placeholder such as \ph{REDACTED\_PERSON\_1}, (3) sends the sanitized message, with the last twelve sanitized messages of the conversation and a system prompt that tells the model to keep placeholders exactly as written, and (4) replaces placeholders in the answer with the original text. The interface shows the lawyer the sanitized text that was sent and the raw answer that came back, so that every message can be checked.

Because the server restores whatever comes back, a page that could call it could ask the model to repeat the placeholders and read the client's details. The server therefore accepts a request only if its \texttt{Host} header is a loopback name and its \texttt{Origin}, if present, is the application or the extension with the pinned identifier, which blocks other extensions and DNS-rebinding pages.

\subsection{Detection}
\label{sec:detection}

Spans come from two kinds of detector and are then reconciled.

\textbf{Pattern detectors.} Forty-nine regular expressions cover thirty kinds of structured identifier: government and tax numbers; dates of birth and ages; telephone numbers, e-mail and web addresses; street addresses; bank, card and IBAN numbers; medical record and insurance numbers; employee identifiers; docket and claim numbers of the client's own matter; vehicle and network identifiers; passwords and API keys; and amounts of money. A number with no distinctive shape is matched only next to its label (``passport no.'', ``account \#'', ``MRN:''), and label and value are replaced together. Dates other than dates of birth are left as written, because limitation periods and deadlines depend on them.

\textbf{Named-entity recognition.} Names of people, organizations and places come from \texttt{dslim/bert-large-NER}~\cite{dslimbertlargener}, a BERT-large model~\cite{devlin2019bert} fine-tuned on the CoNLL-2003 news corpus~\cite{tjongkimsang2003conll}, pinned to one revision. Sub-word predictions are aggregated by the label of the first sub-word, each span is widened to whole words, and touching spans with the same label are merged. Three additions deal with the ways this model fails on legal text.

\emph{Windows.} The model reads at most 512 tokens and silently ignores the rest. Text is therefore cut into windows of 1,500 characters that overlap by 300 and begin and end at spaces. A window is counted in tokens before it is read and split in two, recursively, if it does not fit: a page of account numbers, dates and citations has two to three times as many tokens per character as prose.

\emph{A second reading.} The model depends on capital letters. In our stress set it missed three in ten full names in the capitals of a case caption (``AFFIDAVIT OF TREVOR BANKS'') and two in three typed without capitals (``my client maria lopez was fired''). A copy of the text is made in which runs of two or more words in capitals, and lines of four or more words with no capital beyond the first, are put in title case, except for a list of function words and common verbs. Windows that changed are read again. From this second reading \aegis{} accepts only people's names of two or more words. Accepting organizations or single words was tried twice and rejected: in title case the model also tags every court and agency in a caption, and reads ``Ai'' as a name.

\emph{Reconciliation.} All spans are sorted by start and length. Where two overlap, the one that starts first wins (the longer, if they start together), and the uncovered tail of the other is redacted too. Without the last rule, ``Dr.Sarah Chen'' sent `` Chen'': the first part looked like a web address, and the name span that overlapped it was dropped.

\subsection{Keeping public law visible}
\label{sec:legal}

Before entity spans are redacted they pass a filter with two parts. Eleven patterns mark \emph{protected references} in the text: United States Code and Code of Federal Regulations citations, section signs, numbered provisions (``Rule 23(a)'', ``Title VII''), named statutes ending in Act, Code and similar words, constitutional amendments, courts and circuits, phrases of the form ``Florida law'', reporter citations, and 45 doctrines named after a case (``Terry stop'', ``Brady material''). A case name is protected only when a reporter citation or a year follows it. Lists of \emph{public terms} hold about 470 entries: agencies, statutes cited by acronym, U.S.\ states, countries, and generic words such as ``IBAN''. Acronyms match only as written, so that ``ADA'' is the statute and ``Ada'' is a person.

An entity span that is a public term, or that lies inside a protected reference, is not redacted. Four rules stop this from freeing a client's name. (1) If a party name of a cited case also appears elsewhere in the message, the case is taken to be the client's own matter and stays redacted (``my client Rivera \ldots{} \emph{Rivera v.\ Harmon} (2024)''). (2) A span the model labels as a person is redacted even if it is also a state or a country (Jordan, Georgia). (3) A short form of a name already in the conversation stays redacted (``Virginia'' after ``Virginia Woods'') when the model labels it a person or an organization. (4) A person or organization followed by a possessive or a connecting word is cut off from the reference that follows it (``Jane Doe in Fair Labor Standards Act litigation''). The filter applies only to entity spans; the pattern detectors are not affected by it.

\subsection{Placeholders and restoration}

A \emph{vault} holds the placeholder table for one conversation, in memory. The same value gets the same placeholder in every message; names, addresses and e-mail addresses are compared without regard to case and spacing, everything else exactly. A later short form reuses the placeholder of the full name when exactly one known name matches: a single word that is the first or last word of a person's name (``Banks'' after ``Trevor Banks'', ``Dr.\ Park'' after ``Angela Park''), or the leading words of an organization's name without its legal suffix. 
Restoration replaces each placeholder in the answer with the original text. The table is discarded with the conversation. Separately, the application keeps the last 100 conversations as the lawyer saw them, in a file on the lawyer's computer, to be read again.

\subsection{Redaction levels}
\label{sec:levels}

Names, contact details, identifying numbers, dates of birth and street addresses are replaced at every level. The levels differ in the \emph{hints} that follow two kinds of placeholder (Table~\ref{tab:levels}). At \textbf{Strict}, the default, an address placeholder is followed by the state, which decides the applicable law and which the U.S.\ health-privacy rule, unlike a city or a street, does not treat as identifying~\cite{hipaa164514}; amounts are hidden. At \textbf{Standard} the hint is the city and state, and an amount is followed by its value rounded to two significant figures. At \textbf{Light}, amounts and place names are sent as written; the server accepts this level only with a flag that the client gave informed consent. The lawyer can also select a state, and the interface then shows what that state's ethics guidance says and which level fits it. The legal basis of the levels is the subject of a companion paper~\cite{cohensasson2026prevention}.

\begin{table}[t]
\centering\small
\caption{What the model sees for ``lives at 4520 Bayshore Drive, Tampa, FL 33611'' and ``earned \$78,400'' at each level (the prefix \texttt{REDACTED\_} is left out here).}
\label{tab:levels}
\begin{tabular}{@{}lll@{}}
\toprule
Level & Address & Amount\\
\midrule
Strict & \ph{ADDRESS\_1} \texttt{\small(FL)} & \ph{MONEY\_1}\\
Standard & \ph{ADDRESS\_1} \texttt{\small(Tampa, FL)} & \ph{MONEY\_1} \texttt{\small($\approx$\$78K)}\\
Light & \ph{ADDRESS\_1} \texttt{\small(Tampa, FL)} & \texttt{\small\$78,400}\\
\bottomrule
\end{tabular}
\end{table}

\subsection{Implementation}

\aegis{} is written in Python. The released application runs the recognition model with ONNX Runtime~\cite{onnxruntime} from a 32-bit floating-point export, which produced the same spans as the original weights on our test texts; an 8-bit export, four times smaller, changed what was redacted and was rejected. The model ships inside the installer (about 1.3\,GB), so nothing is downloaded at run time.

\section{Evaluation Design}
\label{sec:setup}

All test material is synthetic. No client information was used at any point.

\subsection{Test sets}

\textbf{Templates (T).} Four hundred prompts were generated from twelve templates, from employment and criminal defense to probate. Each prompt was filled with known invented values: 2,858 in all, of which 2,586 are direct identifiers in eleven categories and 272 are amounts of money. Each prompt also names one or two real statutes, rules or cases that should survive (494 references). Personal names come from six pools of twenty given names and twenty surnames, each associated with a different origin.

\textbf{Stress (S).} In the manner of behavioral testing~\cite{ribeiro2020checklist}, the stress set plants a name in seven presentations, 200 sentences each: ordinary prose; a surname alone; a full name in the capitals of a caption; a full name typed in lower case; the last row of a small table; a first name that is also a place, a legal term or a common word (Georgia, Jordan, Miranda, Chase, Grace); and an organization in capitals.

\textbf{Long documents (L).} Sixty documents, each made of ten new template prompts (3,125 characters on average, \LongIds{} identifiers), test whether recognition reaches text beyond the model's 512 tokens.

\textbf{Held-out (H).} T and S were used during development: the defects they exposed were fixed, so results on them describe the tool on text it was tuned for. Benchmarks of language models meet the same problem with fixed test sets, and test cases generated anew are one answer to it~\cite{huang2026trustgen}. For an estimate on text it was not tuned for, three separate sessions of a language model (Claude Fable 5.2) wrote \HoItems{} prompts from written instructions. The instructions define fourteen identifier types and ask for the registers in which lawyers actually write: a question typed fast, pasted intake notes, a pasted e-mail with its signature block, memo prose, an excerpt of a caption or record, a list. The prompts cover sixteen practice areas. The writers were told to read nothing but the instructions, in particular not the tool, its patterns, its tests or the other test sets, and not to write text that is easy or hard to detect. They annotated every identifier in each prompt (\HoIds{} in all, \HoDirect{} of them direct identifiers) and the public legal references a model would need (\HoKeep{}). A script checked that every annotated string occurs verbatim. H was written after the code of version 1.3.1 was frozen, and the results below are from the first and only run.

\subsection{Systems}

We test \aegis{} 1.3.1 at Strict, its default. We compare it with Presidio 2.2.366~\cite{presidio} in its default configuration: the spaCy pipeline \texttt{en\_core\_web\_lg} 3.8.0~\cite{honnibal2020spacy} with every predefined English recognizer, all entity types and no score threshold. Presidio is the baseline of earlier studies~\cite{pilan2022tab,zhou2025rescriber}; we did not tune it. We also run \aegis{} with parts removed: the recognition model alone, as published, applied once to the whole text; the pattern detectors alone; and the full tool without the second reading, without the legal filter, and without windows.

\subsection{Measures}

The text a system would send is aligned with the original, which shows which characters were replaced. An identifier counts as \emph{removed} only if every character of every identifying piece of it was replaced, wherever it occurs: for a person, each part of the name; for an organization, its distinctive word (``Halvern'' in ``Halvern Logistics LLC''); for an address, the house number, the street and the ZIP code; for anything else, the whole value. A number replaced only in part is not removed. We report the share of identifiers removed, with Wilson 95\% intervals~\cite{wilson1927probable}, and the share of prompts in which every direct identifier was removed. For usefulness we report the share of public legal references that remain readable word for word and, on H, how many replaced spans match no annotated identifier. All runs used the PyTorch build of the model on a laptop processor (Intel Core Ultra 7 268V, 32\,GB of memory); no GPU was used.

\section{Results}
\label{sec:results}

\subsection{Development sets}

\begin{table}[t]
\centering\small
\setlength{\tabcolsep}{2.6pt}
\caption{Templates (T): identifiers fully removed (\%), by category. Presidio: default configuration. ``Model'' and ``Patterns'' are the two halves of \aegis{} run alone.}
\label{tab:template}
\begin{tabular}{@{}lrrrrr@{}}
\toprule
 & $n$ & \aegis{} & Presidio & Model & Patterns\\
\midrule
\tableinput generated/table_template.tex 
\bottomrule
\end{tabular}
\end{table}

On T, \aegis{} removed \TplStrictDirectK{} of \TplStrictDirectN{} direct identifiers (\TplStrictDirectPct\%; 95\% interval \TplStrictDirectCI) and left all 494 legal references readable (Table~\ref{tab:template}). The one miss is a surname repeated alone at the start of a sentence (``Banks earned \ldots''), which the recognizer did not tag. Every name in five of the six pools was removed. The three levels removed direct identifiers identically and differed only in the hints of Table~\ref{tab:levels}, which appeared as designed for every address and amount.

Neither half of the tool is close to sufficient alone. The recognition model by itself removes the names and nothing else (\TplNerOnlyDirectPct\% of direct identifiers), and it hides all but \TplNerOnlyRefsK{} of the 494 legal references, because statutes, courts and case names are entities to it. The pattern detectors by themselves remove every structured identifier and no name (\TplPatternsOnlyDirectPct\%).

Presidio's default configuration removed \TplPresidioDirectPct\% of direct identifiers, and every one of them in only \TplPresidioCleanK{} of the 400 prompts. It finds people's names (\TplPresidioPersonPct\%) and identifiers with a fixed format. It has no recognizer for organizations, docket numbers, passwords or API keys, it removed \TplPresidioAddrPct\% of street addresses in full, and it replaced medical record and policy numbers only in part. It left \TplPresidioRefsPct\% of the legal references readable: it replaces the dates, places and names in them.

\begin{figure}[t]
\centering
\input{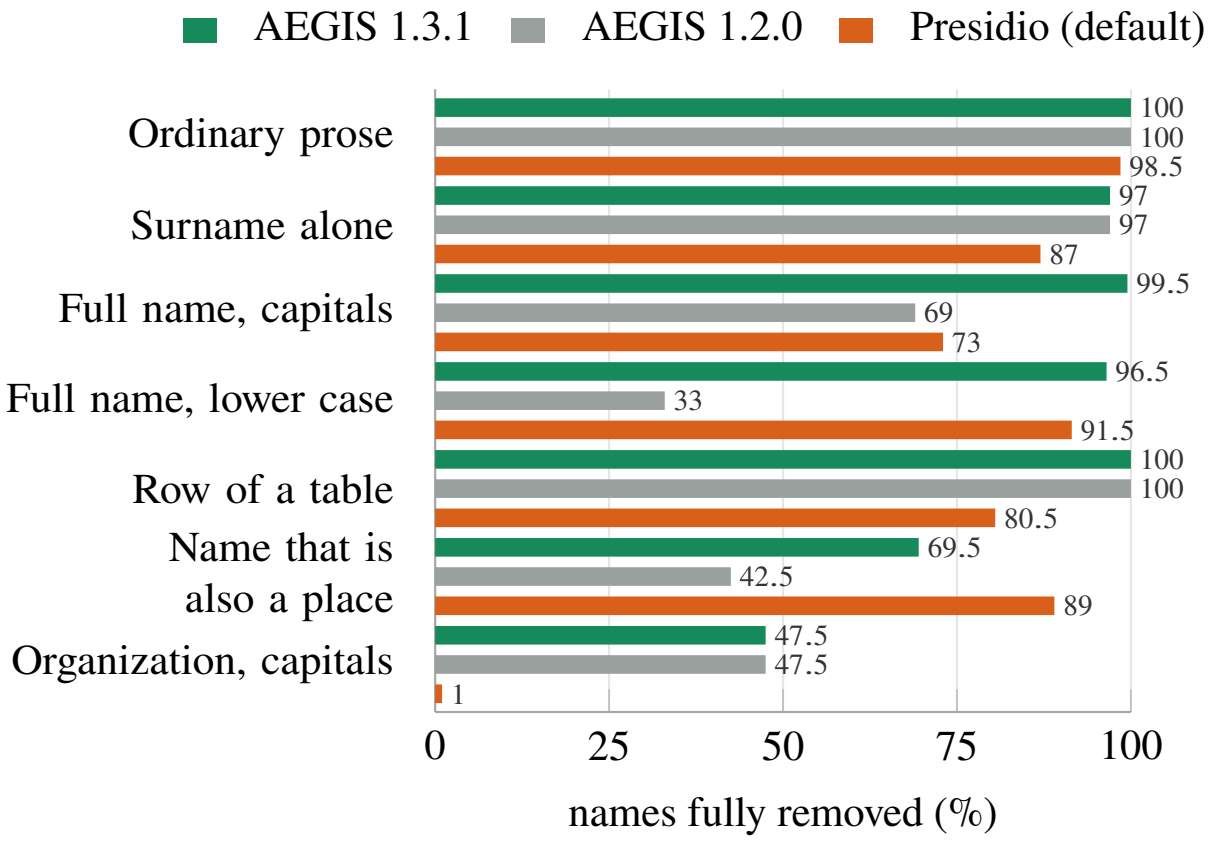}
% Figure 2: the stress conditions. Coordinates come from generated/stress_plot.tex.
\definecolor{cgreen}{HTML}{178A5B}
\definecolor{corange}{HTML}{D9601A}
\definecolor{cgray}{HTML}{9AA09D}
\begin{tikzpicture}
\begin{axis}[
  xbar, bar width=3.5pt,
  width=0.73\columnwidth, height=5.7cm,
  xmin=0, xmax=100,
  enlarge y limits=0.09,
  ytick={1,...,7},
  yticklabels/.expanded={\StressLabels},
  yticklabel style={font=\footnotesize, align=right, text width=2.75cm},
  xtick={0,25,50,75,100},
  xticklabel style={font=\footnotesize},
  xlabel={names fully removed (\%)}, xlabel style={font=\footnotesize},
  axis line style={draw=black!35}, tick style={draw=black!35},
  xmajorgrids, grid style={draw=black!10},
  axis y line*=left, axis x line*=bottom,
  ytick style={draw=none},
  nodes near coords, nodes near coords style={font=\tiny, text=black!80, anchor=west, inner sep=1.5pt},
  point meta=x, nodes near coords={\pgfmathprintnumber[fixed,precision=1]{\pgfplotspointmeta}},
  legend style={font=\footnotesize, draw=none, fill=none, at={(0.38,1.03)}, anchor=south, legend columns=3, column sep=5pt},
  legend image code/.code={\fill[#1,draw=none] (0cm,-0.08cm) rectangle (0.22cm,0.08cm);},
  reverse legend,
  clip=false,
]
\addplot[fill=corange, draw=none] coordinates {\StressPresidio};
\addplot[fill=cgray, draw=none] coordinates {\StressOld};
\addplot[fill=cgreen, draw=none] coordinates {\StressStrict};
\legend{Presidio (default), \aegis{} 1.2.0, \aegis{} 1.3.1}
\end{axis}
\end{tikzpicture}
\caption{Stress set (S): share of 200 sentences per presentation in which the planted name was fully removed.}
\label{fig:stress}
\end{figure}

\textbf{Harder presentations.} Figure~\ref{fig:stress} shows where recognition breaks. \aegis{} 1.3.1 removes the name in at least \StrStrictFiveMin\% of sentences in five of the seven presentations. (In three lower-case sentences half of a hyphenated Korean given name stayed: ``min-jun'' was sent as ``min-'' and a placeholder.) Two remain weak. It removes \StrStrictAmbigPct\% of single first names that are also places or legal terms. This is the price of the filter of Section~\ref{sec:legal}: with the filter switched off all 200 are removed, but so are all except \TplNoLegalFilterRefsK{} of the 494 legal references on T. And it removes \StrStrictOrgCapsPct\% of organizations in capitals, for the reason given in Section~\ref{sec:detection}. The second reading is what carries the caption and lower-case cases: without it the same tool removes \StrNoSecondPassCapsPct\% of full names in capitals and \StrNoSecondPassLowerPct\% in lower case. Presidio's recognizer depends less on capitals (\StrPresidioLowerPct\% in lower case) but loses names in tables and captions, and finds almost no organization.

\textbf{Long documents.} On L, \aegis{} removed all \LongIds{} identifiers, among them all \LongStrictNamesN{} names. With windows switched off, the model reads only the start of each document: it removed \LongNoWindowsFirstPct\% of the names in the first tenth of a document, \LongNoWindowsMidPct\% in the sixth, and none in the last three (\LongNoWindowsNamesPct\% overall). Long pastes are normal in legal work, and the failure is silent.

\subsection{Held-out set}

\begin{table}[t]
\centering\small
\caption{Held-out set (H): identifiers fully removed (\%). First and only run. The last two rows are not direct identifiers; Strict hides them by design.}
\label{tab:heldout}
\begin{tabular}{@{}lrrr@{}}
\toprule
 & $n$ & \aegis{} & Presidio\\
\midrule
\tableinput generated/table_heldout.tex 
\bottomrule
\end{tabular}
\end{table}

On H, \aegis{} removed \HoStrictDirectK{} of \HoStrictDirectN{} direct identifiers (\HoStrictDirectPct\%; 95\% interval \HoStrictDirectCI) and Presidio \HoPresidioDirectPct\% (Table~\ref{tab:heldout}). \aegis{} removed every direct identifier in \HoStrictCleanK{} of the 180 prompts, Presidio in \HoPresidioCleanK.

Names held up on text the tool had never seen: \HoStrictPersonPct\% of people and \HoStrictOrgPct\% of organizations were removed, with every e-mail address, telephone number, Social Security number and date of birth. Of the \HoStrictMissAll{} identifiers not fully removed, \HoStrictMissNumbers{} are identifying numbers in layouts the patterns do not know: agency charge and receipt numbers (``563-2024-01942'', ``LIN2390214776''), account numbers with internal dashes, license plates, badge numbers and user names. Templates could not show this: their author and the patterns' author have the same layouts in mind. Presidio, which treats long digit strings more broadly, removed more financial account numbers and government identifiers than \aegis{} did.

Another \HoStrictMissAddresses{} are street addresses. The address pattern expects street, city, state and ZIP code in a row, and an apartment or suite number between street and city breaks it. In \HoStrictMissAddrZip{} of these the street was still replaced but the ZIP code was sent; in the other \HoStrictMissAddrStreet{} the house number was sent as well. The remaining misses are names: \HoStrictMissOrgs{} organizations, \HoStrictMissOrgsCaps{} of them in the capitals of a caption, statement or header, and \HoStrictMissPeople{} people, each written in capitals or in a line typed without them (``can tomasz get books and records'').

Usefulness also falls on H. \aegis{} left \HoStrictKeepPct\% of the legal references readable (\HoStrictKeepK{} of \HoKeep), against \HoPresidioKeepPct\% for Presidio. Those it hid are of three kinds: citation forms the patterns do not cover (state codes in their local style such as ``750 ILCS 5/602.7'', California-style and ``Matter of'' case citations, court rules, abbreviations such as ``N.D.\ Ga.''); state agencies and statutes known by acronyms that are not on the lists (EMTALA, PLRA); and reported cases hidden by the filter's own first rule, because the lawyer went on to refer to the case by a party's name (``Carpenter'', ``Upjohn''). Of the \HoStrictSpans{} spans \aegis{} replaced, \HoStrictExtra{} (\HoStrictExtraPct\%) matched no annotated identifier, mostly pieces of such citations, form numbers, vehicle models and nationalities. For Presidio the figure is \HoPresidioExtra{} of \HoPresidioSpans{} (\HoPresidioExtraPct\%), mostly dates.

\subsection{What each part contributes}

\begin{table*}[t]
\centering\small
\caption{Ablation. T: direct identifiers removed and legal references kept. S: full names removed in capitals and in lower case. L: names removed in long documents. H: direct identifiers removed and legal references kept. All in percent; ``--'' means not run.}
\label{tab:ablation}
\begin{tabular}{@{}lrrrrrrr@{}}
\toprule
 & T removed & T refs kept & S capitals & S lower case & L names & H removed & H refs kept\\
\midrule
\tableinput generated/table_ablation.tex 
\bottomrule
\end{tabular}
\end{table*}

Table~\ref{tab:ablation} removes one part at a time. On T and H the \emph{legal filter} costs nothing in identifiers removed and decides usefulness (its price is the ambiguous first names of S): without it the tool keeps \TplNoLegalFilterRefsK{} of 494 references on T and \HoNoLegalFilterKeepK{} of \HoKeep{} on H. The \emph{second reading} does nothing on templates, which are written in ordinary case, and carries the caption and lower-case rows of S; on H it recovers seven more names. \emph{Windows} matter only for long text, and there they decide the result.

\subsection{Speed and restoration}

With nothing else running, \aegis{} took a median of \TimeTplMedian\,s per prompt on T (mean \TimeTplWords{} words; 90th percentile \TimeTplPNinety\,s), \TimeHoMedian\,s on H (mean \TimeHoWords{} words; 90th percentile \TimeHoPNinety\,s), and \TimeLongMedian\,s on the long documents. Presidio's smaller model takes about a hundredth of a second per prompt. Against the answer time of the cloud model, a median of 28 to 30\,s in the experiment of Section~\ref{sec:quality}, the delay is small.

Restoring the sanitized prompt reproduced the input exactly for \TplStrictRestored{} of the 400 prompts on T. In the other 34, all from one template, a surname that the prompt used alone came back as the full name, because both forms share one placeholder.

\subsection{What testing found}
\label{sec:history}

Version 1.2.0 of \aegis{} passed its own test suite and looked reliable in demonstrations. A structured adversarial review of the code then found fifteen defects, eight of which let identifying information through. (1) Windows were sized in characters, so a page of account numbers exceeded 512 tokens and the names after it were never read. (2) A statute pattern swallowed the name in front of it (``Jane Doe in Fair Labor Standards Act litigation''). (3) ``Ada'' and ``Rico'' matched the acronyms ADA and RICO, and a person called Jordan matched the country. (4) In ``password is hunter2'' the word ``is'' was redacted and the password sent. (5) Dates of birth with the month spelled out, nine-digit passports and other common formats were not matched. (6) Of two partly overlapping spans the later was dropped whole (``Dr.Sarah Chen'' sent `` Chen''). (7) Only the host of a web address was replaced, and the path, which often holds a user name, was sent. (8) Names in the capitals of a caption were missed.

On T, version 1.2.0 removed \TplOldDirectPct\% of direct identifiers. It removed only \TplOldDobPct\% of dates of birth and \TplOldGovPct\% of government identifiers, and it hid 35 of the 494 legal references. The stress test then found what the review had missed. The version that fixed all fifteen defects still removed only \StrMidLowerPct\% of full names typed in lower case; the second reading of such lines raised this to \StrStrictLowerPct\% (Figure~\ref{fig:stress}).

Three observations carry over to any tool of this kind. The failures were silent and depended on the input. Most came from the code around the recognizer, not from the recognizer. And a fix that widens detection competes with usefulness: accepting organizations from the second reading caught all 200 test organizations in capitals but hid the court or agency in 20 of 45 captions, and was rejected twice.

\section{What Redaction Costs in Answer Quality}
\label{sec:quality}

Redaction is only useful if the model can still do the legal work. We ran thirty synthetic legal tasks through the complete chat path of version 1.3.0, whose redaction is that of 1.3.1, in three arms: with the text sent as typed, at Standard, and at Strict. The tasks are the application's twenty example prompts, two multi-turn conversations, four tasks whose answer turns on an amount or a place, a drafting task, a prompt-injection e-mail, and two tasks with no personal data. Each lists the points a good answer should make. Each was answered twice per arm by the default model (Claude Sonnet 5.5), because the same model can answer the same legal question differently from one run to the next~\cite{cohensasson2026stochastic}.

Two language models (Claude Fable 5.2 and Claude Opus 5.5) served as judges, a method that agrees with human preferences often but not always~\cite{zheng2023judging}. They graded each answer as the model wrote it, placeholders in place, on a rubric: overall professional quality from 1 to 10, the share of the task's key points covered, whether there is a major legal error, and whether a lawyer could act on the answer. Before the run, both judges gave the lowest score to an empty answer, to ``I don't know'', and to a confident answer to the wrong question. Quality is the mean of the two judges on a scale from 0 to 1. Differences are paired by task, with a 95\% bootstrap interval from 10,000 resamples of tasks.

\begin{table}[t]
\centering\small
\caption{Answer quality by arm (30 tasks, two answers each). $\Delta$: paired difference from the arm with the text sent as typed. Major error: answers in which a judge found a major legal error.}
\label{tab:quality}
\setlength{\tabcolsep}{3pt}
\begin{tabular}{@{}lcccc@{}}
\toprule
Arm & Quality & $\Delta$ [95\% interval] & Key & Major\\
 & (0--1) & & points & error\\
\midrule
As typed & 0.858 & & 0.98 & 1/60\\
Standard & 0.855 & $-0.003$ [$-0.022$, $+0.014$] & 0.99 & 2/60\\
Strict & 0.827 & $-0.032$ [$-0.060$, $-0.006$] & 0.94 & 0/60\\
\bottomrule
\end{tabular}
\end{table}

Standard cost nothing the test could measure (Table~\ref{tab:quality}). Strict cost 0.032, and the loss has a plain cause. Three of the four tasks that turn on an amount or a place ask the model to add or compare figures, and at Strict the model does not see figures. It gave the method and asked for the numbers, and the judges scored those answers 0.73 against 0.83 without redaction. On the other twenty-six tasks Strict scored 0.84 against 0.86. Each judge alone put Strict lowest and Standard within 0.01 of the arm with no redaction. None of the three major legal errors was connected to redaction.

Placeholders survived the round trip. In one of the 120 answers to redacted prompts the model shortened the label of a placeholder, which then could not be restored. One failure is instructive: the recognizer replaced the word ``FinTech'' in one task as if it were a name, and the answers were then less sure that a rule for financial institutions applied. Over-redaction is a quality risk, as a missed name is a privacy risk.

For scale, an earlier run of the same tasks at Standard across eight model configurations gave mean quality from 0.64 to 0.88: the choice of model moved quality by 0.23, the choice of level by 0.03.

The judges were told in every arm that the assistant works behind a privacy layer, and the key points of the four amount-or-place tasks were written with Standard's hints in mind. Section~\ref{sec:limits} gives the limits of this experiment.

\section{Limitations}
\label{sec:limits}

\aegis{} removes direct identifiers. It does not judge whether what remains identifies someone, and descriptions often do~\cite{staab2024beyond,lison2021anonymisation}; the lawyer still has to read what is sent. No real client text was used, by design. Templates understate the variety of real prompts, which is why we added the held-out set, but a language model wrote that set: it may share blind spots with other models, its annotations were checked by a script and not by a second annotator, and it covers United States matters in English only. Presidio was run as installed; a configuration built for legal text would close part of the gap. Beyond the gaps measured above, amounts in other currencies, in words or without a dollar sign are sent as written. The quality experiment had model judges, thirty tasks and one answering model; a study with practicing lawyers as graders is the natural next step. The tool was tested on prompts written as lawyers write them. People who represent themselves send their own details to the same models, and their share of federal civil plaintiffs rose from 11.3\% to 16.9\% after generative AI became available~\cite{cohensasson2026prose}; their writing was not tested. Finally, a redacted prompt is not thereby privileged, and redaction does not replace reading the provider's terms or, where a jurisdiction requires it, the client's consent~\cite{cohensasson2026prevention}.

\section{Conclusion}

Removing client identifiers on the lawyer's own computer is practical. On templated prompts \aegis{} removes nearly every planted identifier and keeps every public legal reference readable; on held-out text it removes \HoStrictDirectPct\% of direct identifiers, against \HoPresidioDirectPct\% for a general tool in its default configuration; and at the Standard level redaction costs no answer quality that we could measure. What makes the difference is specific to legal text: detectors for the identifiers legal matters carry, a recognizer made to read captions and hurried typing, and a filter that knows a cited case from a client.

Two findings matter beyond this tool. Redaction quality cannot be taken from a demonstration: a version that passed its own tests leaked in eight ways that a review found, and in a ninth that a stress test found. And the number to report is the held-out one. The gap between \TplStrictDirectPct\% on development text and \HoStrictDirectPct\% on held-out text is the size of what a lawyer must still check, in the sanitized prompt that the interface shows for every message.

\section*{Acknowledgments}
Supported by a 2025--2026 University of Miami Fellowship in the Arts \& Humanities (Award No.\ UM AHF 2025-6404). The author thanks Zak Djahed, Savannah Sparks, Gabriella Bertolotti and Aleck Aroyo, student researchers at the Miami Law \& AI Lab.

{\raggedright
\bibliographystyle{unsrtnat}
\bibliography{refs}
}

\end{document}